\PassOptionsToPackage{unicode}{hyperref}
\PassOptionsToPackage{hyphens}{url}
\documentclass[
  12pt]{article}
\usepackage{setspace}

\usepackage{amsmath,amsthm,amsfonts,amssymb,bm}
\usepackage{graphicx}
\usepackage{natbib}
\usepackage{booktabs,multirow}
\usepackage{algorithm,algorithmicx,algpseudocode}

\usepackage[hidelinks]{hyperref}
\usepackage{url}

\newtheorem{theorem}{Theorem}
\newtheorem{proposition}{Proposition}
\newtheorem{corollary}{Corollary}

\newtheorem{assumption}{Assumption}

\newtheorem{remark}{Remark}

\newcommand{\bE}{\mathbb E}
\newcommand{\bP}{\mathbb P}

\newcommand{\KL}{\mathrm{KL}}

\usepackage{iftex}
\ifPDFTeX
  \usepackage[T1]{fontenc}
  \usepackage[utf8]{inputenc}
  \usepackage{textcomp} %
\else %
  \usepackage{unicode-math}
  \AtBeginDocument{\let\bm\symbfit\let\setminus\smallsetminus}
  \defaultfontfeatures{Scale=MatchLowercase}
  \defaultfontfeatures[\rmfamily]{Ligatures=TeX,Scale=1}
\fi
\usepackage{lmodern}
\ifPDFTeX\else  
\fi
\IfFileExists{upquote.sty}{\usepackage{upquote}}{}
\IfFileExists{microtype.sty}{%
  \usepackage[]{microtype}
  \UseMicrotypeSet[protrusion]{basicmath} %
}{}
\makeatletter
\@ifundefined{KOMAClassName}{%
  \IfFileExists{parskip.sty}{%
    \usepackage{parskip}
  }{%
    \setlength{\parindent}{0pt}
    \setlength{\parskip}{6pt plus 2pt minus 1pt}}
}{%
  \KOMAoptions{parskip=half}}
\makeatother
\makeatletter
\ifx\paragraph\undefined\else
  \let\oldparagraph\paragraph
  \renewcommand{\paragraph}{
    \@ifstar
      \xxxParagraphStar
      \xxxParagraphNoStar
  }
  \newcommand{\xxxParagraphStar}[1]{\oldparagraph*{#1}\mbox{}}
  \newcommand{\xxxParagraphNoStar}[1]{\oldparagraph{#1}\mbox{}}
\fi
\ifx\subparagraph\undefined\else
  \let\oldsubparagraph\subparagraph
  \renewcommand{\subparagraph}{
    \@ifstar
      \xxxSubParagraphStar
      \xxxSubParagraphNoStar
  }
  \newcommand{\xxxSubParagraphStar}[1]{\oldsubparagraph*{#1}\mbox{}}
  \newcommand{\xxxSubParagraphNoStar}[1]{\oldsubparagraph{#1}\mbox{}}
\fi
\makeatother

\usepackage{longtable,booktabs,array}
\usepackage{calc} %
\usepackage{etoolbox}
\makeatletter
\patchcmd\longtable{\par}{\if@noskipsec\mbox{}\fi\par}{}{}
\makeatother
\IfFileExists{footnotehyper.sty}{\usepackage{footnotehyper}}{\usepackage{footnote}}
\makesavenoteenv{longtable}
\usepackage{graphicx}
\makeatletter
\def\maxwidth{\ifdim\Gin@nat@width>\linewidth\linewidth\else\Gin@nat@width\fi}
\def\maxheight{\ifdim\Gin@nat@height>\textheight\textheight\else\Gin@nat@height\fi}
\makeatother
\setkeys{Gin}{width=\maxwidth,height=\maxheight,keepaspectratio}
\makeatletter
\def\fps@figure{htbp}
\makeatother

\makeatletter
\@ifpackageloaded{caption}{}{\usepackage{caption}}
\AtBeginDocument{%
\ifdefined\contentsname
  \renewcommand*\contentsname{Table of contents}
\else
  \newcommand\contentsname{Table of contents}
\fi
\ifdefined\listfigurename
  \renewcommand*\listfigurename{List of Figures}
\else
  \newcommand\listfigurename{List of Figures}
\fi
\ifdefined\listtablename
  \renewcommand*\listtablename{List of Tables}
\else
  \newcommand\listtablename{List of Tables}
\fi
\ifdefined\figurename
  \renewcommand*\figurename{Figure}
\else
  \newcommand\figurename{Figure}
\fi
\ifdefined\tablename
  \renewcommand*\tablename{Table}
\else
  \newcommand\tablename{Table}
\fi
}
\@ifpackageloaded{float}{}{\usepackage{float}}
\floatstyle{ruled}
\@ifundefined{c@chapter}{\newfloat{codelisting}{h}{lop}}{\newfloat{codelisting}{h}{lop}[chapter]}
\floatname{codelisting}{Listing}

\makeatother
\makeatletter
\@ifpackageloaded{caption}{}{\usepackage{caption}}
\@ifpackageloaded{subcaption}{}{\usepackage{subcaption}}
\makeatother

\ifLuaTeX
  \usepackage{selnolig}  %
\fi
\usepackage[]{natbib}
\usepackage{bookmark}

\IfFileExists{xurl.sty}{\usepackage{xurl}}{} %
\hypersetup{
  pdftitle={Learning Deep Sufficient Representation with Privacy Guarantee},
  pdfauthor={Yeheng Ge, Shuyuan Wu, Jian Huang}}

\begin{document}

\def\spacingset#1{\renewcommand{\baselinestretch}%
{#1}\small\normalsize} \spacingset{1}

{
\title{Learning Deep Sufficient Representation with Privacy Guarantee}
\author{
\normalsize 
Yeheng Ge$^a$, 
\
Shuyuan Wu$^{b \ *},$ 
\
Jian Huang$^{a,c}$\thanks{Co-corresponding author. E-mail: j.huang@polyu.edu.hk}\\ 
{\small $^{a}$Department of Data Science and Artificial Intelligence, The Hong Kong Polytechnic University}\\
{\small $^{b}$School of Statistics and Data Science, Shanghai University of Finance and Economics}\\
{\small $^{c}$Department of Applied Mathematics, The Hong Kong Polytechnic University}
}
  \maketitle
}

\bigskip

\begin{abstract}
Learning low-dimensional representations that preserve response-relevant
information is a central goal of sufficient dimension reduction. Such representations are often shared and reused in downstream tasks.
However, a shared representation may disclose information about the individual
records used to learn it. To protect these records, we propose \textbf{PREL-UDE}, a framework for \textbf{P}rivate
deep sufficient 
\textbf{RE}presentation 
\textbf{L}earning with \textbf{U} statistics and \textbf{D}oubly clipping 
\textbf{E}stimation. 
To bound the influence of each record in the U-statistic type objective, we clip both the tuple-level gradients and their record-wise averages. 
We then aggregate the clipped gradients through momentum and release the momentum with Gaussian noise.
We establish a finite-step, record-level Gaussian differential privacy
guarantee for the entire training trajectory. 
Under Bernstein, approximation, and algorithmic conditions, a PAC-Bayesian
analysis yields an excess risk bound for the randomized estimator at the
H\"older nonparametric rate up to logarithmic factors. {The
Kullback--Leibler complexity term of the bound depends explicitly on the
Gaussian noise of the privacy mechanism and thus characterizes the trade-off
between the privacy budget and statistical accuracy.}
Extensive simulations and two real data analyses confirm the finite-sample
performance of PREL-UDE.
\end{abstract}
\setstretch{1.8}
\noindent%
{\it Keywords:} 
Differential privacy;
PAC-Bayesian analysis;
randomized estimator;
sufficient representation.
\vfill

\newpage
\spacingset{1.8} %

\section{Introduction}
\label{sec:introduction}

Learned representations provide low-dimensional features that can be shared
and reused for prediction and statistical analysis
\citep{yosinski2014transferable,ge2025transfer}. Such reuse makes protecting
the training records 
a critical concern, since models
trained on sensitive data may expose information about individual training
records \citep{abadi2016deep}. 
At the same time, a useful representation should retain the information in
the covariates relevant to the response. 
Learning a low-dimensional sufficient representation under differential privacy is therefore an important problem.

Deep neural networks can learn nonlinear sufficient representations
\citep{huang2024deep,chen2024deep}, but these methods are trained without
privacy protection. A standard framework for such protection is
differential privacy, which requires that the distribution of the output
change only slightly when one record is replaced
\citep{dwork2014algorithmic,dong2022gaussian}. For neural networks, this
requirement is commonly met by differentially private stochastic gradient
descent (DP-SGD) \citep{abadi2016deep}, which clips the gradient of each
record and adds Gaussian noise to each update. 
Although DP-SGD is directly applicable to deep sufficient representation learning, this approach is inefficient for two reasons. First, sufficient representations are often learned by
maximizing dependence measures \citep{huang2024deep,chen2024deep}, which are
naturally estimated by U-statistics.
For U-statistics, each record contributes to multiple gradient terms, so replacing one record changes the gradients of all other records in the batch.
Clipping these gradients alone therefore yields
a sensitivity that does not decrease with the batch size
\citep{chaudhuri2024private}. Second, training a deep network involves many
updates, and the privacy loss accumulates across them. Under a fixed privacy
budget, each update must therefore carry a large amount of noise
\citep{abadi2016deep,dong2022gaussian}. It is therefore of great interest to design clipping and updating rules that achieve strong model performance under a limited privacy budget.

Privacy protection also complicates the statistical analysis of the learned representation. Because noise
is injected at every update, the learned representation remains random given
the data. 
Existing analyses of deep sufficient dimension reduction concern
the minimizer of the empirical criterion
 \citep{huang2024deep,chen2024deep}. 
 Their error bounds are based solely on VC-type complexity and do not quantify the effect of training noise on
statistical accuracy of the randomized estimator. 
PAC-Bayesian analysis provides a natural framework for such a bound,
because it measures the complexity of a randomized estimator through its
Kullback--Leibler divergence from a reference distribution
\citep{catoni2007pac,mhammedi2019pac}.

In this paper, we propose PREL-UDE for private deep sufficient
representation learning. Its criterion combines generalized martingale
difference divergence (GMDD) \citep{chen2024deep} with a covariance penalty, which can be expressed as a fourth-order U-statistic. 
To bound the influence of each record, we propose a double clipping procedure. We first clip the gradient of each term of the U-statistic. For each record, we then average the clipped gradients over the terms that involve it and clip this average. 
To reduce the accumulated privacy loss, we aggregate the clipped gradients through momentum and release the noisy momentum, rather than the processed gradient. 
Based on the Hoeffding decomposition of the U-statistic
\citep{hoeffding1948class}, PAC-Bayesian analysis \citep{catoni2007pac},
and the approximation theory of ReLU networks for H\"older functions
\citep{schmidt2020nonparametric}, we establish an excess risk bound for the
private estimator. Under a fixed privacy budget, the estimator attains the
nonparametric convergence rate up to logarithmic factors. 

Our main contributions are threefold. 
First, we derive an excess
risk bound for the private estimator whose complexity term depends
explicitly on the injected noise. When the noise is calibrated to a fixed
privacy budget, the estimator attains the nonparametric rate for
H\"older-smooth targets up to logarithmic factors. 
Second, we establish record-level Gaussian differential
privacy \citep{dong2022gaussian} for the full training trajectory and the
released representation. Compared with releasing each clipped gradient
directly, momentum reduces the accumulated privacy loss by a factor
proportional to the number of batches per epoch. This result yields an
explicit noise calibration for fixed target budget. 
Third, we show that double clipping
reduces the influence of each record at the rate $1/b$ in the batch size
$b$, whereas clipping only the per-record averages does not. It also
balances clipping bias and privacy noise more effectively than clipping at a
single level. 
Simulations and two real data analyses
demonstrate the finite-sample performance of PREL-UDE.

The remainder of this paper is organized as follows.
Section~\ref{sec:preliminaries} introduces the statistical target, the population
criterion, and the randomized estimation framework.
Section~\ref{sec:methodology} presents the private representation learning
procedure. Section~\ref{sec:theory} establishes its statistical and privacy
guarantees and analyzes the clipping distortion.
Section~\ref{sec:simulation} reports numerical studies, and
Section~\ref{sec:real-data} analyzes the Communities and Crime
data and the CIFAR-10 and STL-10 image data.
Section~\ref{sec:discussion} concludes with a discussion. Proofs and additional experimental details
are provided in the Supplementary Materials.

\section{Statistical target and population criterion}
\label{sec:preliminaries}

\subsection{Sufficient representation learning via GMDD}
\label{subsec:sufficient-representations}
\label{subsec:population-criterion}
\label{subsec:penalized-gmdd}

Let $\mathcal D_n=\{Z_i=(X_i,Y_i):i=1,\ldots,n\}$ consist of independent
observations from a common distribution $P$, where $X\in\mathbb R^d$ and
$Y\in\mathbb R^q$. We seek a measurable representation
$R:\mathbb R^d\to\mathbb R^r$, with $r<d$, that retains all information in
$X$ relevant to $Y$. Following the formulation of nonlinear sufficient
dimension reduction \citep{lee2013general}, a representation is sufficient if
\begin{equation*}
Y\perp X\mid R(X).
\end{equation*}
Thus, the conditional distribution of $Y$ given $X$ depends on $X$ only
through $R(X)$. 

Generalized martingale difference divergence (GMDD) measures
conditional mean dependence \citep{li2023generalized,chen2024deep}. 
Following \citet{chen2024deep}, we define
\begin{equation*}
\begin{aligned}
\mathcal D_\kappa^2(R)
&:=\operatorname{GMDD}\{R(X)\mid Y\}\\
&=-\mathbb E\!\left[
\{R(X)-\mathbb ER(X)\}^{\mathsf T}
\{R(X')-\mathbb ER(X)\}\kappa(Y,Y')\right],
\end{aligned}
\end{equation*}
where $(X',Y')$ is an independent copy of $(X,Y)$. This nonnegative
quantity measures how the conditional means of the representation
coordinates vary with $Y$. We use the response kernel
\begin{equation}
\label{eq:response-kernel}
\kappa(y,y')=\int_{\mathbb R^q\setminus\{0\}}
\bigl[1-\cos\{s^{\mathsf T}(y-y')\}\bigr]\,\Lambda(\mathrm ds),
\qquad y,y'\in\mathbb R^q,
\end{equation}
where $\Lambda$ is a finite symmetric L\'evy measure on
$\mathbb R^q\setminus\{0\}$. Different choices of $\Lambda$ yield different
response kernels.  If $\Lambda$ has full support, it vanishes if and
only if $\mathbb E\{R(X)\mid Y\}=\mathbb ER(X)$ almost surely.
Supplementary Section~E.1 gives further details.

An invertible affine transformation standardizes any representation with
finite positive definite covariance without changing its information.
We encourage this normalization through the penalized objective
\begin{align*}
\mathcal L_{\lambda}(R)
=-\mathcal D_\kappa^2(R)
+\lambda\left\|\operatorname{Cov}\{R(X)\}-I_r\right\|_F^2,
\qquad \lambda>0,
\end{align*}
where $I_r$ is the $r\times r$ identity matrix and $\|\cdot\|_F$ denotes the
Frobenius norm. The first term favors response-relevant coordinates, while the
covariance penalty regulates their variances and discourages linear
redundancy. 
Let $\mathcal R$ denote a class of measurable representations
$R:\mathbb R^d\to\mathbb R^r$ on which $\mathcal L_\lambda$ is finite, and
suppose that $\mathcal L_\lambda$ has a minimizer over this class,
$R^\star\in\operatorname*{arg\,min}_{R\in\mathcal R}
\mathcal L_{\lambda}(R).$

The central $\sigma$-field $\mathcal G_{Y\mid X}$ is the smallest
sub-$\sigma$-field of $\sigma(X)$ satisfying
$Y\perp X\mid\mathcal G_{Y\mid X}$ \citep{lee2013general}. We assume that it
exists. It is the target of nonlinear sufficient dimension reduction.
The following coverage condition connects $R^\star$ with
$\mathcal G_{Y\mid X}$. Under this condition, $R^\star$ is sufficient and
exhaustive.

\begin{assumption}[Coverage of a population minimizer]
\label{ass:population-coverage}
The population minimizer $R^\star$ satisfies
\[
\sigma\{R^\star(X)\}=\mathcal G_{Y\mid X},
\qquad\text{up to $P$-null sets}.
\]
\end{assumption}

Let $\mathcal H=L^2_0(P_X)$ be the space of centered square-integrable
functions of $X$, with $\dim(\mathcal H)\ge r$. For $f,g\in\mathcal H$,
define $\mathcal T_\kappa$ by $\langle f,\mathcal T_\kappa g\rangle
=-\bE[f(X)g(X')\kappa(Y,Y')]$. This operator is compact, self-adjoint
and positive semidefinite.
Write $\rho_1\ge\rho_2\ge\cdots$ for its positive eigenvalues with
multiplicity, appending zeros as needed. Let $u_1,\ldots,u_r$ be
orthonormal eigenfunctions for the first $r$ eigenvalues. Put
$d_j=1+\rho_j/(2\lambda)$ and
$R_\lambda=(\sqrt{d_1}u_1,\ldots,\sqrt{d_r}u_r)^{\mathsf T}$.
For $R^\circ=R-\bE R(X)$, define
$d_\star(R)=\inf_{O^{\mathsf T}O=I_r}
\|R^\circ-O(R^\star)^\circ\|_{L_2(P_X)}$.

We next introduce the following spectral condition.
\begin{equation*}
R_\lambda\in\mathcal R,\qquad \gamma:=\rho_r-\rho_{r+1}>0.
\tag{S}\label{eq:joint-spectral}
\end{equation*}
As in principal subspace estimation, the eigengap at $r$
identifies the leading $r$-dimensional subspace even when some of
the first $r$ eigenvalues coincide \citep{vu2013minimax,reiss2020nonasymptotic,chen2024deep}.

\begin{proposition}[Identification and curvature of the joint criterion]
\label{prop:joint-curvature}
Under \eqref{eq:joint-spectral}, $R_\lambda$ minimizes $\mathcal L_\lambda$
over $\mathcal R$, and every minimizer equals $R_\lambda$ up to some
affine transformation. Moreover, for every $R\in\mathcal R$,
$\mathcal L_\lambda(R)-\mathcal L_\lambda(R^\star)
\ge (\sqrt{2}-1)\gamma\,d_\star(R)^2$.
\end{proposition}

All minimizers therefore generate the same $\sigma$-field up to
$P$-null sets. Under Assumption~\ref{ass:population-coverage}, they are
all sufficient and exhaustive. Supplementary
Section~A.9 gives the proof.

\begin{remark}[Representation dimension and spectral coverage]
\label{rem:representation-dimension-coverage}
Even when a scalar sufficient representation exists, multiple leading
eigenfunctions of $\mathcal T_\kappa$ may be needed to generate the central
$\sigma$-field. Assumption~\ref{ass:population-coverage} requires the chosen
dimension $r$ to ensure such coverage. Without coverage, the spectral target
and excess risk guarantees remain valid under their respective assumptions.
Data-driven selection of $r$ under privacy constraints warrants further
investigation.
\end{remark}

\subsection{Randomized deep representation estimators}
\label{subsec:randomized-estimators}

We parameterize the population target using a feedforward neural network
$R_w:\mathbb R^d\to\mathbb R^r$ with $L$ hidden layers and parameter vector
$w\in\mathbb R^p$. Specifically,
\begin{equation*}
R_w(x)
=W_{L+1}\circ\rho\circ W_L\circ\cdots\circ\rho\circ W_1(x),
\end{equation*}
where $W_\ell(z)=A_\ell z+b_\ell$ is the affine map at layer $\ell$, and
$\rho(u)=\max\{u,0\}$ is the ReLU activation applied componentwise. The
vector $w$ collects all network weights and biases, and the output layer has
dimension $r$. Such networks provide flexible approximation classes for
nonlinear statistical targets \citep{schmidt2020nonparametric}. 

Let $w_0$ be an initial value chosen independently of the
data. The parameter is then updated by 
\begin{align}
w_{t}=w_{t-1}-\eta_{t-1}v_{t-1}+\sigma_{t-1}\xi_{t},
\qquad t=1,\ldots,T,
\label{eq:noisy-parameter-update}
\end{align}
where $\eta_t>0$ and $\sigma_t>0$ are prescribed step sizes and noise scales.
The vector $v_t\in\mathbb R^p$ is a data-dependent update direction,
$v_t=\gamma_t(w_t,\mathcal D_n,\mathcal H_t)$ for $t=0,\ldots,T-1$,
where $\gamma_t$ is a prescribed measurable function and $\mathcal H_t$ collects
the preceding iterates, auxiliary optimizer states, and any batch-selection
randomness available at step $t$.
The Gaussian noise $\xi_{t}\sim N(0,I_p)$ is drawn
independently of the data and of all previous randomness.

The terminal iterate defines the randomized representation estimator
\begin{equation*}
\widehat R(x)=R_{\widehat w}(x),\qquad \widehat w=w_T.
\end{equation*}
Conditional on $\mathcal D_n$, the injected noise makes $\widehat w$ and
$\widehat R$ random. We therefore analyze the conditional output law
$\mathcal Q_n=\operatorname{Law}(\widehat w\mid\mathcal D_n)$, characterizing the effect of injected noise during the training
procedure. 

\section{Private representation learning with  double clipping and momentum release}
\label{sec:methodology}

\subsection{Empirical learning criterion}
\label{subsec:empirical-criterion}

To learn $R_w$ from the observed sample, we express the population objective
$\mathcal L_\lambda(R_w)$ by an unbiased fourth-order U-statistic. For
$n\geq4$, define
\begin{equation}
\widehat{\mathcal L}_{n,\lambda}(R_w)
=\binom{n}{4}^{-1}
\sum_{1\leq i_1<i_2<i_3<i_4\leq n}
h_w(Z_{i_1},Z_{i_2},Z_{i_3},Z_{i_4}),
\label{eq:empirical-objective}
\end{equation}
where $h_w=-h_w^G+\lambda h_w^C$ combines the GMDD and covariance-penalty
components.

For four observations, write $u_j=R_w(X_j)$, $j=1,\ldots,4$. The two
symmetric kernels are
{\small
\begin{align}
h_w^G(Z_1,Z_2,Z_3,Z_4)
&=-\operatorname{Sym}_4\!\left[
(u_1-u_3)^{\mathsf T}(u_2-u_4)\kappa(Y_1,Y_2)\right],
\label{eq:gmdd-empirical-kernel}\\
h_w^C(Z_1,Z_2,Z_3,Z_4)
&=\operatorname{Sym}_4\!\Bigl[
\frac14\bigl\{(u_1-u_2)^{\mathsf T}(u_3-u_4)\bigr\}^2
-\frac12\|u_1-u_2\|_2^2
-\frac12\|u_3-u_4\|_2^2+r\Bigr],
\label{eq:covariance-empirical-kernel}
\end{align}
}%
where $\operatorname{Sym}_4$ averages the expression over all $24$
permutations of the four observation indices.
We use a fourth-order U-statistic because, when the mean
of $R_w(X)$ is unknown, unbiased estimation of either term requires four
distinct observations.

\subsection{Construction of the clipped update direction}
\label{subsec:two-level-clipping}
In the following, we introduce the updating details for
minimizing $\widehat{\mathcal L}_{n,\lambda}(R_w)$ in
\eqref{eq:empirical-objective}. Specifically,
at iteration $t$, let $\mathcal B_t$ be a batch of size $b\geq4$.
For a four-tuple $S=\{i_1,i_2,i_3,i_4\}\subseteq\mathcal B_t$, with
$i_1<i_2<i_3<i_4$, write $Z_S=(Z_{i_1},Z_{i_2},Z_{i_3},Z_{i_4})$ and define
\begin{equation*}
g(S,w_t)=\left.\nabla_w h_w(Z_S)\right|_{w=w_t}.
\end{equation*}
This gradient includes both the GMDD and covariance-penalty components.
Let $\Pi_\tau(v)=v\min\{1,\tau/\|v\|_2\}$ for $v\neq0$, with
$\Pi_\tau(0)=0$, denote clipping at level $\tau$. For thresholds
$\tau_1,\tau_2>0$, we consider the following double-clipped query:
\begin{equation}
\begin{aligned}
H_{t,i}
&=\binom{b-1}{3}^{-1}
\sum_{\substack{S\subseteq\mathcal B_t,\ |S|=4\\i\in S}}
\Pi_{\tau_1}\{g(S,w_t)\},\\
q_t&=\frac1b\sum_{i\in\mathcal B_t}\Pi_{\tau_2}(H_{t,i}).
\end{aligned}
\label{eq:two-level-query}
\end{equation}
We call $H_{t,i}$ the local average of record $i$. It
averages all the clipped gradients of the tuples that contain $i$.

The two levels of clipping play different roles. 
If only $H_{t,i}$ is
clipped, that is, $\tau_1=\infty$, replacing record $j$ changes $H_{t,i}$
for every $i\in\mathcal B_t$, because each $g(S,w_t)$ enters the local
averages of four records. Each $\Pi_{\tau_2}(H_{t,i})$ may then change by
up to $2\tau_2$, which does not decrease with $b$
\citep{chaudhuri2024private}. If only $g(S,w_t)$ is clipped, the sensitivity is $8\tau_1/b$, since a fraction
$4/b$ of these gradients involve record $j$. However, because $g(S,w_t)$
typically has a larger norm than the average $H_{t,i}$, a threshold
$\tau_1$ small enough to control the sensitivity truncates a large
proportion of these gradients and discards substantial information in the
update. Double clipping uses a larger threshold for $g(S,w_t)$ and
a smaller one for $H_{t,i}$. It thus balances
clipping bias and privacy noise more effectively.
Section~\ref{subsec:privacy-guarantees} gives the sensitivity for general
$\tau_1$ and $\tau_2$ and studies their choice.

\subsection{Randomized estimation via noisy queries}
\label{subsec:private-learning}

Under a finite privacy budget, injected noise can obscure
the gradient information needed for this optimization. 
Therefore, efficient
optimization is  important: the learning procedure should make
effective use of each privatized update.
To this end, the data holder averages double-clipped queries through
momentum before adding noise. Combining recent gradient directions aims
to smooth fluctuations across batches and provide a more stable signal
for learning the representation. 

Formally, initialize $m_{-1}=0$. At iteration $t$, compute $q_t$ from
Section~\ref{subsec:two-level-clipping}. The data holder internally computes
the momentum state and its noisy query:
\begin{equation}
\label{eq:perturbed-query}
\begin{aligned}
m_t&=\beta_{\mathrm{pre}}m_{t-1}+(1-\beta_{\mathrm{pre}})q_t,\\
\widetilde q_t&=m_t+s_t\xi_{t+1},
\qquad \xi_{t+1}\sim N(0,I_p).
\end{aligned}
\end{equation}
Here $\beta_{\mathrm{pre}}\in[0,1)$ is the pre-noise momentum coefficient
and $s_t>0$ is the query-noise scale.
The Gaussian vector $\xi_{t+1}$ is independent of all
preceding randomness. The query $q_t$ enters $m_{t'}$, $t'\ge t$, with weight
$(1-\beta_{\mathrm{pre}})\beta_{\mathrm{pre}}^{t'-t}$, so its contribution
to later releases decays geometrically.

A direct update uses the noisy momentum query itself:
\begin{equation}
w_{t+1}=w_t-\eta_t\widetilde q_t
=w_t-\eta_t m_t-\eta_t s_t\xi_{t+1},
\label{eq:direct-noisy-momentum-update}
\end{equation}
for $t=0,\ldots,T-1$, where $\eta_t>0$ is the step size and $w_0$ is initialized independently of
the data. This has the same transition distribution as
\eqref{eq:noisy-parameter-update}, with
drift direction $v_t=m_t$ and noise scale $\sigma_t=\eta_t s_t$.

Algorithm~\ref{alg:private-representation} summarizes the learning procedure.
We consider two representation estimators: the terminal estimator $R_{w_T}$. 

\begin{algorithm}[!htbp]
\setstretch{1.2}
\caption{Private representation learning with double clipping and momentum release}
\label{alg:private-representation}
\begin{algorithmic}[1]
\Require Data $\mathcal D_n$; batch size $b\geq4$; horizon $T$;
thresholds $\tau_1,\tau_2>0$; step sizes $\eta_t>0$;
noise scales $s_t>0$; pre-noise momentum coefficient
$\beta_{\mathrm{pre}}\in[0,1)$;
nonempty averaging set $\mathcal T\subseteq\{1,\ldots,T\}$ specified before training.
\State Initialize $w_0$ independently of the data and set $m_{-1}=0$.
\For{$t=0,\ldots,T-1$}
  \State Select $\mathcal B_t$ using the prescribed data-independent batch protocol.
  \State Compute $g(S,w_t)=\nabla_w h_w(Z_S)|_{w=w_t}$ for each four-tuple $S\subseteq\mathcal B_t$.
  \State Form $H_{t,i}$ by averaging $\Pi_{\tau_1}\{g(S,w_t)\}$ over all four-tuples containing $i$.
  \State Set $q_t=b^{-1}\sum_{i\in\mathcal B_t}\Pi_{\tau_2}(H_{t,i})$.
  \State Internally compute $m_t=\beta_{\mathrm{pre}}m_{t-1}+(1-\beta_{\mathrm{pre}})q_t$
  and $\widetilde q_t=m_t+s_t\xi_{t+1}$, with independent
$\xi_{t+1}\sim N(0,I_p)$.
\State Update $w_{t+1}=w_t-\eta_t\widetilde q_t$.
\EndFor
\State \Return $R_{w_T}$.
\end{algorithmic}
\end{algorithm}

The released queries can also be used by adaptive
optimizers, such as Adam and RMSprop%
. These optimizers use only the
released queries and a data-independent initialization, so they incur no
additional privacy loss by post-processing \citep{dong2022gaussian}.
Supplementary Section~A.8 gives the
details.

\section{Theoretical guarantees}
\label{sec:theory}

\subsection{Statistical convergence of randomized estimators}
\label{subsec:statistical-analysis}
\begingroup
\clubpenalty=10000
\widowpenalty=10000

We study the population excess risk of the randomized representations
constructed in Section~\ref{subsec:private-learning}.
For fixed $\kappa$ and $\lambda$, write $\mathcal L=\mathcal L_\lambda$,
$\mathcal L_n=\widehat{\mathcal L}_{n,\lambda}$, and define
$\mathcal E(R)=\mathcal L(R)-\mathcal L(R^\star)$.
Here $R^\star$ is the population minimizer from
Section~\ref{subsec:sufficient-representations}.
Denote $\widehat w=w_T$ as  the estimator, and write $\mathcal Q_n=\operatorname{Law}(\widehat w\mid\mathcal D_n)$.
Our target is the conditional mean excess risk,
\begin{equation*}
\mathcal E(\mathcal D_n)
=\mathcal Q_n[\mathcal E]
=\bE[\mathcal L(R_{\widehat w})-\mathcal L(R^\star)\mid\mathcal D_n].
\end{equation*}
Here $\mathcal Q_n[f]$ denotes integration with respect to the conditional
output law. The expectation averages over training randomness, leaving
$\mathcal E(\mathcal D_n)$ random only through the training sample.

Let $\ell_w=h_w-h_{R^\star}$, where $h_{R^\star}$ denotes
the kernel $h_w$ with $R_w$ replaced by $R^\star$, and write
$\mathcal E_n(R_w)=\mathcal L_n(R_w)-\mathcal L_n(R^\star)$ for the empirical
excess risk. For independent copies $Z'_2,Z'_3,Z'_4$ of $Z$, set
$\psi_w(z)=\bE\ell_w(z,Z'_2,Z'_3,Z'_4)-\mathcal E(R_w)$.
The Hoeffding decomposition gives
\begin{equation*}
\mathcal E_n(R_w)-\mathcal E(R_w)
=\frac4n\sum_{i=1}^n\psi_w(Z_i)+\operatorname{Rem}_n(w),
\end{equation*}
where $\operatorname{Rem}_n$ contains the canonical terms of orders two to
four. 

Let $\mathcal R_n=\{R_w:w\in\mathcal W_n\}\subseteq\mathcal R$ be ReLU
networks with parameter space $\mathcal W_n=\mathbb R^{p}$,
depth $L_n$, and $p$  trainable
coefficients. The network structure and trainable connections are specified before training and the architecture, and hence $p$, may depend on $n$.
The network truncates each output coordinate to a fixed
interval that contains the range of the corresponding coordinate of
$R^\star$. Its outputs are thus bounded uniformly over $\mathcal W_n$.

\begin{assumption}[Statistical regularity]
\label{ass:statistical-regularity}
The following conditions hold with constants independent of $n$.
\begin{enumerate}
\item[(i)] \textbf{Boundedness and complexity.}
There are $0<M,K_\kappa<\infty$ such that
$\|R^\star\|_{\infty,2}\leq M$,
$\sup_{R\in\mathcal R_n}\|R\|_{\infty,2}\leq M$, and
$|\kappa(y,y')|\leq K_\kappa$, where
$\|R\|_{\infty,2}=\sup_x\|R(x)\|_2$.
For a deterministic $V_n\geq1$ and a fixed $A_0\geq e$,
\[
\log N(\epsilon M,\mathcal R_n,L_2(\nu))
\leq V_n\log(A_0/\epsilon),\qquad 0<\epsilon\leq1,
\]
for every probability measure $\nu$ on the input domain. Here $N$ is the
covering number under the distance
$\{\int\|R(x)-S(x)\|_2^2\,d\nu(x)\}^{1/2}$.
The representation and projected kernel classes are pointwise separable.
\item[(ii)] \textbf{Projected Bernstein condition.}
The first projection satisfies
$\bE\psi_w(Z)^2\leq K_1\mathcal E(R_w)$ for all $w\in\mathcal W_n$,
with a constant $K_1>0$.
\item[(iii)] \textbf{Smoothness and stationarity.}
The input domain is $[-B,B]^d$, with $B>0$ and $d,r$ fixed, and each
coordinate of $R^\star$ belongs to a fixed H\"older ball of smoothness
$\alpha>0$. The directional derivative of $\mathcal L$ at $R^\star$
vanishes along $R-R^\star$ for each comparison representation used in
the approximation argument.
\end{enumerate}
\end{assumption}

The first two conditions yield a risk bound for output laws that reach
sufficient empirical accuracy. Smoothness and stationarity will then
determine the approximation term in that bound. 
For a fixed population satisfying \eqref{eq:joint-spectral},
the boundedness conditions in part~(i) imply part~(ii) by
Proposition~\ref{prop:joint-curvature} and Supplementary
Remark~A.14.

\begin{remark}[Scope of the statistical analysis]
\label{rem:statistical-optimization-scope}
To focus on statistical accuracy, we impose an empirical accuracy condition
on the selected output law. Fix a deterministic comparator $w_n^\circ\in\mathcal W_n$, which
approximates $R^\star$ within the network class, and a reference law
$\mathcal P_n$ on $\mathcal W_n$ that does not depend on the training
sample. We assume
\begin{equation}
\begin{split}
\operatorname{Opt}_n(\mathcal Q_n)
&:=\mathcal Q_n[\mathcal L_n]
   -\inf_{w\in\mathcal W_n}\mathcal L_n(R_w)\leq c_0\left[
\mathcal E(R_{w_n^\circ})
+\frac{\KL(\mathcal Q_n\|\mathcal P_n)+V_n}{n}\right],
\end{split}
\label{eq:empirical-optimization-error}
\end{equation}
where $\mathcal Q_n[\mathcal L_n]=\int\mathcal L_n(R_w)\,d\mathcal Q_n(w)$
and $c_0$ is independent of $n$. For asymptotic statements, this condition
is assumed to hold with probability tending to one.
Under this condition, the optimization contribution can be absorbed into
the approximation and complexity terms and is therefore omitted from the
bounds below.
\end{remark}
\begin{theorem}[Risk bound under adequate empirical optimization]
\label{thm:statistical-oracle}
Suppose parts~(i)--(ii) of Assumption~\ref{ass:statistical-regularity}
hold and $n\geq4$. Fix a deterministic comparator
$w_n^\circ\in\mathcal W_n$ and a reference law $\mathcal P_n$ on
$\mathcal W_n$ independent of the training sample. 
For every $0<\delta<1$, with probability at least $1-\delta$,
simultaneously for all output laws $\mathcal Q_n$ satisfying
\eqref{eq:empirical-optimization-error},
\begin{equation}
\mathcal E(\mathcal D_n)\leq C_{\mathrm{or}}
\left[
\mathcal E(R_{w_n^\circ})
+\frac{\KL(\mathcal Q_n\|\mathcal P_n)+\log(3/\delta)}{n}
+{\zeta_n}(\delta/3)
\right].
\label{eq:statistical-oracle}
\end{equation}
Here
\begin{equation}
{\zeta_n}(\delta):=C_{\mathrm{rem}}\sum_{j=2}^4
\left\{\frac{V_n+2+\log(3/\delta)}{n}\right\}^{j/2}.
\label{eq:statistical-remainder}
\end{equation}
The constants $C_{\mathrm{or}}$ and $C_{\mathrm{rem}}\geq1$ are independent
of $n,V_n,\delta$ and depend only on the fixed assumption constants;
$C_{\mathrm{or}}$ may also depend on the multiplier in the empirical
optimization condition.
\end{theorem}

The three terms in \eqref{eq:statistical-oracle} correspond to population
approximation error, the complexity of the randomized output, and the
higher-order U-statistic remainder. 
For bounded ReLU networks, $V_n\lesssim pL_n\log(e p)$
\citep{bartlett2019nearly,vandervaart1996weak}. Thus, for fixed $\delta$ and
$V_n/n\to0$, the remainder is $O(V_n/n)$.
Supplementary
Sections~A.1--A.4
give the output truncation and the proof.

Fix the learning protocol before observing the data. Replace the released
queries by independent $N(0,s_t^2I_{p})$ vectors while keeping the same
initialization, batch sequence, optimizer, and output rule. This defines a data-independent
reference law $\mathcal P_{\mathrm{ref},n}$. Relative entropy and data
processing \citep{cover2006elements} give
\begin{equation}
\KL(\mathcal Q_n\|\mathcal P_{\mathrm{ref},n})
\leq\frac12\sum_{t=0}^{T-1}
\bE\!\left[\frac{\|m_t\|_2^2}{s_t^2}\,\middle|\,\mathcal D_n\right].
\label{eq:statistical-query-kl}
\end{equation}
The expectation is over training randomness conditional on $\mathcal D_n$.
This bound connects risk to the momentum state and the noise schedule for
each prescribed optimizer, including Adam and RMSprop. Supplementary
Section~A.6 gives the construction and proof.

We now choose the network size to balance approximation error with the
two complexity contributions in \eqref{eq:statistical-oracle}.

\begin{theorem}[Conditional H\"older rate]
\label{thm:statistical-holder-rate}
Suppose Assumption~\ref{ass:statistical-regularity} holds. Choose bounded
ReLU architectures with a fixed sparsity pattern containing a deterministic
approximant $R_{w_n^\circ}$ satisfying
$\|R_{w_n^\circ}-R^\star\|_{\infty,2}
\leq n^{-\alpha/(2\alpha+d)}$, with
\[
p=O\{n^{d/(2\alpha+d)}\log n\},\qquad L_n=O(\log n).
\]
Fix an output rule of Algorithm~\ref{alg:private-representation} and
a data-independent reference law $\mathcal P_n$.
Suppose the empirical optimization condition in
Theorem~\ref{thm:statistical-oracle} holds with probability tending to one
for this reference law and the same comparator.
Given $\KL(\mathcal Q_n\|\mathcal P_n)=\widetilde O_{\bP}(p)$, then
\begin{equation}
\mathcal E(\mathcal D_n)
=\widetilde O_{\bP}\left(n^{-2\alpha/(2\alpha+d)}\right).
\label{eq:statistical-holder-rate}
\end{equation}
{For $\mathcal P_n=\mathcal P_{\mathrm{ref},n}$, the KL condition
holds if the right-hand side of \eqref{eq:statistical-query-kl} is
$\widetilde O_{\bP}(p)$.}
Here $\widetilde O_{\bP}$ suppresses fixed powers of $\log n$,
and probability is over the training sample.
\end{theorem}

ReLU approximation of H\"older functions \citep{schmidt2020nonparametric}
provides the stated architecture sizes. Population stationarity makes the
approximation contribution quadratic, giving
$\mathcal E(R_{w_n^\circ})\lesssim n^{-2\alpha/(2\alpha+d)}$.
The selected architectures satisfy
$V_n\lesssim n^{d/(2\alpha+d)}(\log n)^3$, so the remainder and
KL contributions in \eqref{eq:statistical-oracle} have the same or
smaller polynomial order as the approximation term.
Supplementary
Sections~A.5--A.7
give the network
construction, the quadratic risk bound, and the probability calculation.

\begin{remark}[Interpretation of the rate]
\label{rem:statistical-rate-interpretation}
The exponent involves the input dimension $d$, with $r$ fixed.
The result concerns excess population risk and allows nonunique
representations. The interpretation of $R^\star$ as sufficient is subject
to Assumption~\ref{ass:population-coverage}. Conditional Markov's inequality
also yields $\mathcal E(R_{\widehat w})
=\widetilde O_{\bP}\{n^{-2\alpha/(2\alpha+d)}\}$ under the joint law
of the sample and training randomness, as shown in Supplementary
Section~A.7.
Under the additional condition \eqref{eq:joint-spectral},
Proposition~\ref{prop:joint-curvature} and
\eqref{eq:statistical-holder-rate} give
$\mathcal Q_n[d_\star^2]
\leq \mathcal Q_n[\mathcal E]/[(\sqrt{2}-1)\gamma]
=\widetilde O_{\bP}\bigl(n^{-2\alpha/(2\alpha+d)}\bigr)$.
Here the squared distance is minimized over orthogonal transformations
after centering each fitted representation.

For the terminal 
estimator, the
empirical accuracy condition is imposed on the selected output law.
Under a privacy-calibrated noise schedule, this condition and
the stated KL order together yield the rate. The cumulative bound in
\eqref{eq:statistical-query-kl} links the KL condition to the clipped
momentum trajectory and the calibrated variances.
As in \citet{schmidt2020nonparametric}, the optimization error
enters the rate through a condition on the fitted output.
\end{remark}
\par\endgroup

\subsection{Privacy guarantees}
\label{subsec:privacy-guarantees}
\begingroup
\clubpenalty=10000
\widowpenalty=10000

We first study the choice of clipping thresholds by balancing clipping
distortion and Gaussian noise in a single gradient query. We then
establish record-level privacy for the full learning procedure.

We demonstrate that 
the sensitivity of the double-clipped query \eqref{eq:two-level-query} at a
fixed parameter $w$ to replacement of one batch record is bounded by
\begin{equation}
\Delta=\frac2b\left[
\min\{\tau_1,\tau_2\}+\min\{(b-1)\tau_2,3\tau_1\}\right].
\label{eq:privacy-sensitivity}
\end{equation}
See Supplementary Lemma~B.4 for details.
At a fixed parameter $w$ and batch size $b$, let
{$\bar g_{\mathcal B}(w)=\sum_{S\subseteq\mathcal B,\,|S|=4}g(S,w)/\tbinom{b}{4}$}
denote the complete, unclipped batch gradient and $q_{\mathcal B}(w)$ the double-clipped query {\eqref{eq:two-level-query}
computed on a batch $\mathcal B$}.
For a given privacy budget $\mu_{\mathrm{step}}>0$, scale the Gaussian noise to the
query sensitivity and write
$\widetilde q_{\mathcal B}(w)=q_{\mathcal B}(w)
+(\Delta/\mu_{\mathrm{step}})\xi$, where $\xi\sim N(0,I_p)$ is
independent of the batch and $\Delta$ is the sensitivity bound in
\eqref{eq:privacy-sensitivity}.  
The mean squared error is
\begin{equation}
\bE\|\widetilde q_{\mathcal B}(w)-\bar g_{\mathcal B}(w)\|_2^2
=\bE\|q_{\mathcal B}(w)-\bar g_{\mathcal B}(w)\|_2^2
+\frac{p\Delta^2}{\mu_{\mathrm{step}}^2}.
\label{eq:privacy-query-mse}
\end{equation}
The expectation is over the batch observations and Gaussian noise.
We select the two thresholds by minimizing an upper bound on this
MSE, balancing clipping distortion and privacy noise.

\begin{theorem}[Optimal clipping threshold]
\label{thm:privacy-thresholds}
Under Assumption~B.9{,} for all sufficiently large batch size
$b$, the uniform upper bound in
\textup{\hbox{\normalfont(B.11)}} for the MSE in
\eqref{eq:privacy-query-mse} has a unique minimizer
$(\tau_{1,b}^{\star},\tau_{2,b}^{\star})$ over
$\tau_1>0$ and $3\tau_1/(b-1)\le\tau_2\le\tau_1$.
The minimizer lies strictly inside this region and satisfies
\begin{equation}
\tau_{1,b}^{\star}\asymp{\{\log(eb)\}^{2}},\qquad
\tau_{2,b}^{\star}\asymp{\log(eb)}.
\label{eq:privacy-threshold-rates}
\end{equation}
\end{theorem}

In Theorem~\ref{thm:privacy-thresholds}, the threshold for gradient terms, $\tau_1$, is of larger order than  the threshold for the local averages, $\tau_2$.
It is natural as 
local
averages have lighter tails than tuple gradients. Accordingly, a
larger threshold for tuple gradients limits clipping distortion, whereas a
smaller threshold for local averages reduces the sensitivity of the query.

We protect replacement of one complete record $(X_i,Y_i)$.
A mechanism satisfies $\mu$-Gaussian differential privacy ($\mu$-GDP) if
every test distinguishing neighboring samples has type II error at least
$G_\mu({\vartheta})=\Phi\{\Phi^{-1}(1-{\vartheta})-\mu\}$ at type I error ${\vartheta}$, where $\Phi$
is the standard normal distribution function \citep{dong2022gaussian}.
Smaller $\mu$ gives stronger privacy. Formal definitions are in
Supplementary Section~E.5.

To analyze the full learning procedure, fix the data-independent batch
sequence and a common history of released queries. Replacing record $i$
changes the momentum state $m_t$ by at most $\Delta_{t,i}$, defined
recursively by
\begin{equation}
\Delta_{-1,i}=0,\qquad
\Delta_{t,i}=\beta_{\mathrm{pre}}\Delta_{t-1,i}
+(1-\beta_{\mathrm{pre}})\Delta\,\mathbf 1\{i\in\mathcal B_t\},
\quad 0\le t<T.
\label{eq:privacy-record-recursion}
\end{equation}
The following theorem establishes record-level GDP for the full
sequence of released queries and the resulting representation estimators.

\begin{theorem}[Record-level Gaussian differential privacy]
\label{thm:privacy-gdp}
Under Assumption~B.12, conditional on
the batch sequence, the sequence of queries released by
Algorithm~\ref{alg:private-representation} satisfies $\mu$-GDP with
\begin{equation}
\mu^2=\max_{1\le i\le n}\sum_{t=0}^{T-1}
\frac{\Delta_{t,i}^2}{s_t^2}.
\label{eq:privacy-gdp}
\end{equation}
The parameter trajectory and terminal representation inherit this guarantee.
\end{theorem}
Then we obtain an epochwise  privacy bound based Theorem~\ref{thm:privacy-gdp}.
\begin{corollary}[Epochwise privacy bound]
\label{cor:privacy-epochs}
Suppose that $b$ divides $n$, put
$J=n/b$, and run $T=EJ$ updates over $E\ge1$ epochs. In each epoch,
the $J$ batches partition all records, and momentum is retained across
epochs. Assume that the query-noise variances
are nondecreasing and take $\beta_{\mathrm{pre}}=e^{-c_\beta/J}$ for fixed
$c_\beta>0$.
Under Assumption~B.12 and the preceding epoch
conditions, the privacy parameter in \eqref{eq:privacy-gdp} satisfies
\begin{equation}
\mu^2\le\frac{\Delta^2 c_\beta\coth c_\beta}{J}
\sum_{e=0}^{E-1}s_{eJ}^{-2},
\label{eq:privacy-epoch-memory}
\end{equation}
where $\coth c_\beta=(e^{c_\beta}+e^{-c_\beta})/(e^{c_\beta}-e^{-c_\beta})$. For constant query-noise variance, the bound becomes
$\mu^2\le\Delta^2c_\beta\coth c_\beta\,E/(Js^2)$. Thus a target budget
$\mu_0>0$ is attained by taking
$s^2=\Delta^2c_\beta\coth c_\beta\,E/(J\mu_0^2)$.
This noise scale equals $\Delta/\mu_{\mathrm{step}}$ in
\eqref{eq:privacy-query-mse} with
$\mu_{\mathrm{step}}=\mu_0\{J/(c_\beta\coth c_\beta\,E)\}^{1/2}$.
\end{corollary}

We compare momentum release with direct gradient release under
the same constant noise scale $s_t\equiv s$. The latter corresponds
to setting $\beta_{\mathrm{pre}}=0$ in \eqref{eq:perturbed-query},
giving $\widetilde q_t=q_t+s\xi_{t+1}$ and the update
$ 
w_{t+1}=w_t-\eta_t(q_t+s\xi_{t+1}).
$ 
Under the same epochwise sampling scheme, each record appears once
per epoch, so adaptive Gaussian composition gives
 $\mu=\Delta\sqrt E/s$.
Corollary~\ref{cor:privacy-epochs} instead gives
$\mu\le(\Delta\sqrt E/s)\sqrt{c_\beta\coth c_\beta/J}$
for momentum release.
Thus, at the same $\Delta$, $E$, and $s$, with fixed $c_\beta$,
the momentum bound is $\sqrt{c_\beta\coth c_\beta/J}
=O((b/n)^{1/2})$ times the bound for direct gradient release.
This factor tends to zero as $b=o(n)$.
Therefore, momentum release provides a stronger GDP guarantee
at the same noise level.

The following example gives the privacy guarantee for a
concrete implementation.

\noindent\textbf{Example (A $2$-GDP calibration with Langevin noise scaling).}
Consider the direct update in Algorithm~\ref{alg:private-representation}: 
$ 
w_{t+1}=w_t-\eta_t m_t-\eta_t s_t\xi_{t+1}
$ with $ \xi_{t+1}\sim N(0,I_p).
$ 
We choose the parameter-noise variance to be proportional to the
step size, as in stochastic gradient Langevin dynamics
(SGLD; \citealp{welling2011bayesian}). 
Take
$b=E=\sqrt n>4$, $T=n$, and $J=n/b=\sqrt{n}$,
$\beta_{\mathrm{pre}}=e^{-1/\sqrt n}$. Set
$\tau_1=c_1\{\log(en)\}^2$ and $\tau_2=c_2\log(en)$,
with sufficiently large fixed, data-independent
constants $c_1,c_2>0$.
With $\Delta$ from \eqref{eq:privacy-sensitivity}, choose
\begin{equation}
\eta_t=\frac{1}{\sqrt n\,(1+t/n)},\qquad
s_t^2=\frac{\Delta^2\coth 1}{4}(1+t/n),
\qquad 0\le t<n.
\label{eq:privacy-sgld-calibration}
\end{equation}
Then
$ 
\eta_t^2s_t^2
=\eta_t \Delta^2\coth 1  / (4\sqrt n),
$ 
which gives the SGLD noise scaling.
By Corollary~\ref{cor:privacy-epochs}, the complete query sequence
and the released representation satisfy $2$-GDP.

\begin{remark}[Privacy and statistical accuracy]
\label{rem:privacy-statistical}
Theorem~\ref{thm:statistical-holder-rate} allows any
data-independent reference law $\mathcal P_n$. For the direct update, a
Gaussian choice of $\mathcal P_n$ verifies its KL condition under a fixed
privacy budget. Consider the $2$-GDP calibration
\eqref{eq:privacy-sgld-calibration} with a deterministic initialization.
Supplementary Lemma~A.33 gives a Gaussian
reference law
$\mathcal P_n$ such that, for every training sample and both output rules,
\[
\KL(\mathcal Q_n\|\mathcal P_n)\le\frac p2\log(4n^5),
\qquad 2\le p\le n^2.
\]
Hence $\KL(\mathcal Q_n\|\mathcal P_n)=\widetilde O_{\bP}(p)$, and the
$2$-GDP estimator attains the H\"older rate
\eqref{eq:statistical-holder-rate} under the remaining conditions of
Theorem~\ref{thm:statistical-holder-rate}.
\end{remark}

\par\endgroup

\section{Numerical studies}
\label{sec:simulation}
\begingroup
\clubpenalty=10000
\widowpenalty=10000

We now examine the finite-sample performance of PREL-UDE
through simulation studies. We compare PREL-UDE with the following
competitors. \textbf{GMDD} \citep{chen2024deep} is the nonprivate counterpart of
PREL-UDE, with the Gaussian perturbation set to zero. \textbf{DP-SIR}
\citep{xia2024dpsir} estimates the linear direction for each response
coordinate by differentially private sliced inverse regression.
We also include \textbf{DP-dCov} as a private
competitor, given the limited choice of methods for deep sufficient
representation learning. We construct it by replacing the GMDD term
in PREL-UDE with the distance covariance between the representation
and the response \citep{szekely2007measuring,huang2024deep}. For the downstream
tasks in Section~\ref{subsec:simulation-transfer}, we also include
\textbf{Target-MLP}, a network trained only on the new sample. All private methods
use the same budget $\mu$. Method details, implementation, and
complete results are given in Supplementary
Section~C.1.

\subsection{Simulation settings}
\label{subsec:simulation-settings}

We generate data from a regression model with a
two-dimensional response. Let
$X\in\mathbb R^d$ have independent coordinates $X_j\sim N(0,1/2)$. Set $u(x)=(x_1+x_2)/\sqrt2$ and $v(x)=x_3+x_4$, and define
\[
 r_1(x)=\frac{\{1+u(x)\}^2-3/2}{\sqrt{5/2}},\qquad
 r_2(x)=\frac{\sin\{v(x)\}}{\sqrt{\{1-\exp(-2)\}/2}}.
\]
The two coordinates of $\bm r(X)=\{r_1(X),r_2(X)\}^{\mathsf T}$
are independent, centered, and have unit variance. The response is
$Y=f(X)+\varepsilon$, where $f(x)=1.5\bm r(x)$ and
$\varepsilon\sim N_2(0,I_2/4)$ is independent of $X$.
Thus $\bm r$ is a two-dimensional sufficient representation.
We consider sample sizes $n\in\{10{,}000,25{,}000,50{,}000\}$ at
covariate dimension $d=50$. To examine the effect of dimension, we also
consider $d\in\{20,30,60\}$ at $n=25{,}000$.
We use GDP budgets $\mu\in\{1,1.5,2,2.5,4,8\}$. Each configuration
has ten replications.

Both PREL-UDE and GMDD use the criterion
\eqref{eq:empirical-objective} with penalty coefficient $\lambda=1.01$
and ReLU networks with linear outputs. We use the Gaussian response kernel
$\kappa(y,y')=c\{1-\exp(-\|y-y'\|_2^2/(2\sigma^2))\}$,
which is obtained from \eqref{eq:response-kernel} by taking
$\Lambda=c\,N(0,\sigma^{-2}I_q)$, where $c,\sigma>0$ and $I_q$ is the
$q\times q$ identity matrix. 
The Gaussian noise in PREL-UDE is calibrated by
Theorem~\ref{thm:privacy-gdp}.
The kernel parameters are computed from the responses in an
independent sample. The bandwidth $\sigma$ is a multiple of the median
pairwise distance \citep{gretton2012kernel}, and $c$ fixes the scale of the
kernel. In practice, the data holder can estimate $(c,\sigma)$ and $r$ from
a hold-out sample disjoint from the protected records, and release them
together with the representation without affecting the privacy guarantee
\citep{ponomareva2023dpfy}. Supplementary
Section~C further reports the comparison
with DP-dCov, the effects of clipping and pre-noise momentum, and the
sensitivity to $r$ and to the response kernel.

\subsection{Representation recovery}
\label{subsec:simulation-recovery}

We evaluate recovery by the distance correlation (DR) between
the learned representation $\widehat R(X)$ and the regression function
$f(X)$. Following \citet{chen2024deep}, we use the normalized unbiased
fourth-order distance-covariance statistic on 1000 independent
test observations.
We also assess predictive accuracy by regressing the
response on each standardized representation by ordinary least squares,
using 2000 independent observations. We then compute the response RMSE and the conditional-mean MSE for
$f(X)$ on a separate test sample of size 5000. Squared errors are averaged over the two response coordinates,
and the evaluation samples are shared across replications.

\begin{figure}[!htbp]
\setstretch{1}
\centering
\includegraphics[width=\linewidth]{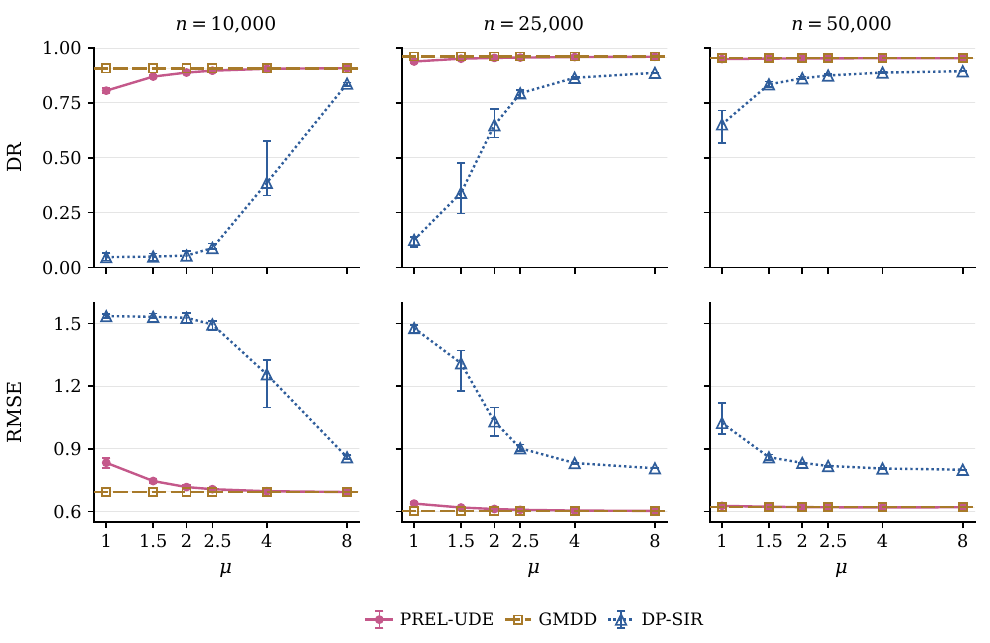}
\caption{Representation recovery at $d=50$. Columns correspond to
$n=10{,}000$, $25{,}000$, and $50{,}000$; rows show DR and the RMSE for the
response. Squared errors are averaged over
the two response coordinates. Points report medians, with error bars
spanning the interquartile range across ten independent
replications using common evaluation samples. Dashed lines with
markers show the GMDD medians, with bands spanning the
interquartile range.}
\label{fig:qs4-direct}
\end{figure}

Figure~\ref{fig:qs4-direct} shows two main findings. First,
PREL-UDE achieves more accurate recovery as the sample size or privacy
budget increases. At $n=50{,}000$, its performance is close to that of
GMDD for all budgets considered. Second, PREL-UDE consistently outperforms DP-SIR. For example,
at $n=25{,}000$ and $\mu=2$, the median RMSEs of PREL-UDE and DP-SIR are
0.6121 and 1.0314, while that of GMDD is 0.6027.

\begin{figure}[!htbp]
\setstretch{1}
\centering
\includegraphics[width=\linewidth]{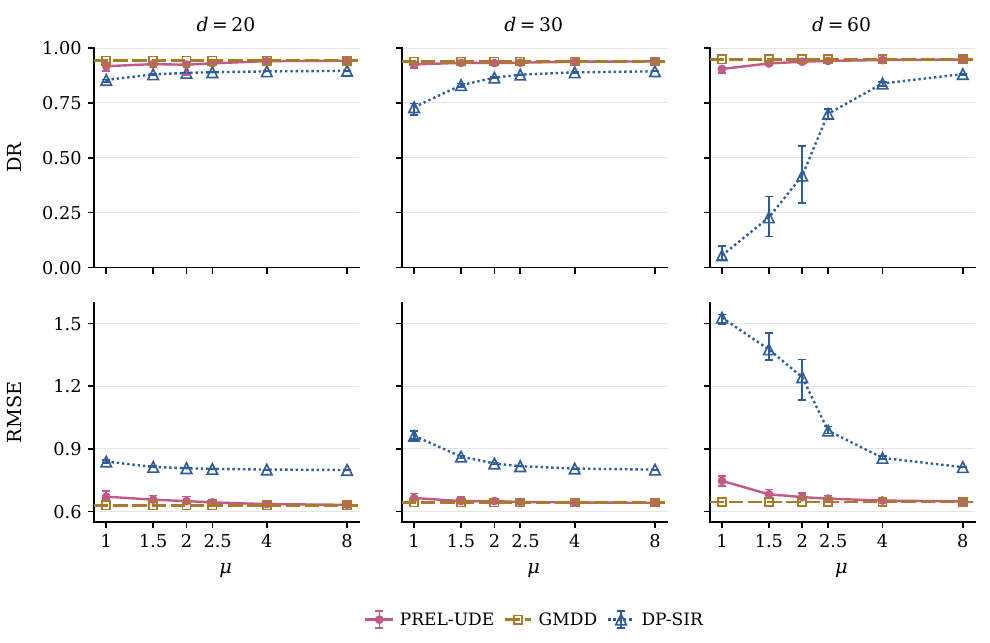}
\caption{Representation recovery at $n=25{,}000$. Columns correspond to
$d=20$, $30$, and $60$. Squared errors are averaged over the
two response coordinates. Points report medians, with error bars
spanning the interquartile range across ten independent replications
using common evaluation samples. Dashed lines with markers show
the GMDD medians at each dimension, with bands spanning
the interquartile range.}
\label{fig:qs4-source-dimension-privacy}
\end{figure}

Figure~\ref{fig:qs4-source-dimension-privacy} gives two further
observations. First, PREL-UDE maintains high DR and low RMSE across
$d=20$, $30$, and $60$. Its performance approaches that of GMDD
as $\mu$ increases, and the gap is small at $\mu=2$ for each
dimension. Second, the advantage over DP-SIR is more pronounced
at higher dimensions under stronger privacy protection.
At $\mu=1$, DP-SIR recovery deteriorates markedly as $d$ increases
from 20 to 60, whereas PREL-UDE retains comparable recovery across
the three dimensions. PREL-UDE also has lower RMSE
than DP-SIR throughout the displayed budget range.

\subsection{Downstream tasks with the released representation}
\label{subsec:simulation-transfer}

The released representation can support downstream tasks,
such as regression and classification with a new response. We illustrate
this in a transfer setting with a frozen representation
\citep{cheng2025transfer}. Specifically, we hold fixed the representation
learned from the protected sample of size $n=25{,}000$. We apply it to the
covariates of a new labeled sample of size $n_T$, called the target sample,
and fit a prediction head on the resulting features. The target covariates
follow the distribution of $X$, and the target responses depend on the
covariates through $\bm r$. Since the target and evaluation samples are
independent of the protected sample, this step is post-processing and
preserves the privacy guarantee of Theorem~\ref{thm:privacy-gdp}.

Let $\bm s(x)=Q\bm r(x)$ with the rotation matrix
$Q=(0.8,-0.6;\,0.6,0.8)$, and define
\[
\begin{aligned}
 m(x)=-1+\frac{1.5}{\sqrt2}\{\sin s_1(x)+\sin s_2(x)\},\quad
 p(x)=\operatorname{expit}\{0.75+3s_1(x)-s_2(x)\}.
\end{aligned}
\]
Here $\operatorname{expit}(z)=e^z/(1+e^z)$. For a target
observation $(X_T,Y_T)$, the regression response is
$Y_T=m(X_T)+\varepsilon_T$, with independent
$\varepsilon_T\sim N(0,1/2)$, and the classification response satisfies
$Y_T\mid X_T=x\sim\operatorname{Bernoulli}\{p(x)\}$.
We report regression RMSE, classification accuracy at threshold $1/2$,
and cross-entropy (CE).

Each prediction head has two inputs, eight hidden ReLU units,
and one linear output, which serves as a logit for classification. We vary
$n_T\in\{50,100,200,500,1000\}$ at $\mu=2$ and
$\mu\in\{1,1.5,2,2.5,4\}$ at $n_T=100$. Each of the ten learned
representations is paired with ten independent target samples. We average the results over the ten target samples for each
representation, then summarize the ten resulting averages. Further details are given in Supplementary
Section~C.1.

\begin{figure}[!htbp]
\setstretch{1}
\centering
\includegraphics[width=\linewidth]{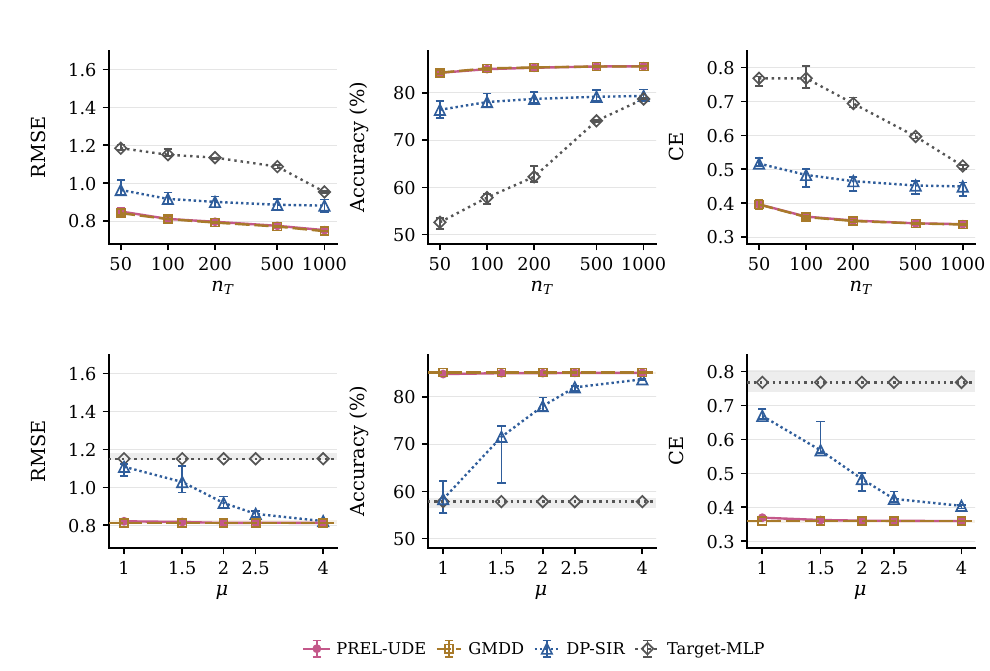}
\caption{Downstream tasks at $n=25{,}000$ and $d=50$. Columns show
regression RMSE, classification accuracy, and cross-entropy. The top
row varies $n_T$ at $\mu=2$; the bottom row varies $\mu$ at
$n_T=100$. Both tasks depend on the two coordinates of $\bm r$.
Points report medians of ten replication-level means, with error bars
spanning their interquartile range; each replication-level mean averages
ten target samples. Horizontal
lines with markers in the bottom row show the budget-independent GMDD
and Target-MLP medians, with bands spanning the interquartile range.}
\label{fig:qs4-transfer}
\end{figure}

Figure~\ref{fig:qs4-transfer} shows two main findings. First,
the performance of PREL-UDE improves as $n_T$ increases and is close to that
of GMDD. At
$n_T=100$, the two methods differ by 0.0008 in median RMSE and by 0.16
percentage points in median accuracy. Second, at $\mu=2$, PREL-UDE
outperforms DP-SIR and Target-MLP for every target sample size, and its
advantage over Target-MLP is largest when labels are scarce. At
$n_T=100$, its median accuracy is 85.04\%, compared with 78.06\% for
DP-SIR and 57.84\% for Target-MLP. The same patterns hold for $d=20$,
$30$, and $60$.

\par\endgroup

\section{Real data analysis}
\label{sec:real-data}

{
\clubpenalty=10000
\widowpenalty=10000
We illustrate PREL-UDE through two real-data analyses. The first
examines prediction from sensitive records. The second examines
downstream classification using a representation learned from a separate
image data set. In both analyses, we compare PREL-UDE with GMDD and DP-SIR
from Section~\ref{sec:simulation} and with \textbf{DP-SGD}
\citep{abadi2016deep}. DP-SGD trains a prediction network with per-record
gradient clipping and Gaussian noise, and the output of its encoder serves
as the representation. The image analysis also includes Target-MLP. All
private methods use the same budget. Supplementary
Section~D gives the implementation details.
{It also reports additional results for DP-dCov in both
analyses and for \textbf{DP-Ridge} on the Communities and Crime data.} DP-Ridge fits ridge
regression from sufficient statistics released with Gaussian noise
\citep{sheffet2017differentially,wang2018revisiting}.
\subsection{Communities and Crime data}
\label{subsec:real-data-crime}

The Communities and Crime data contain 1994 US communities, 122
socio-economic and law-enforcement predictors, and a violent-crime-rate
response \citep{redmond2002data,redmond2002communities}. We treat each
community as one protected record and follow the preprocessing of
\citet{chen2024deep}. For each of 20 random splits, 1300 communities form
the protected sample, 100 are used to fit a least-squares
regression of the response on the learned representation, and 594 are used
to evaluate prediction.

PREL-UDE learns a one-dimensional representation with a $122$--$16$--$1$
ReLU encoder and the Gaussian kernel. Its noise is calibrated
to $\mu\in\{1,2,4,8\}$ by Theorem~\ref{thm:privacy-gdp}.
DP-SGD uses the same $122$--$16$--$1$ network under
squared-error loss.

\begin{figure}[!htbp]
{
\setstretch{1}
\centering
\includegraphics[width=\linewidth]{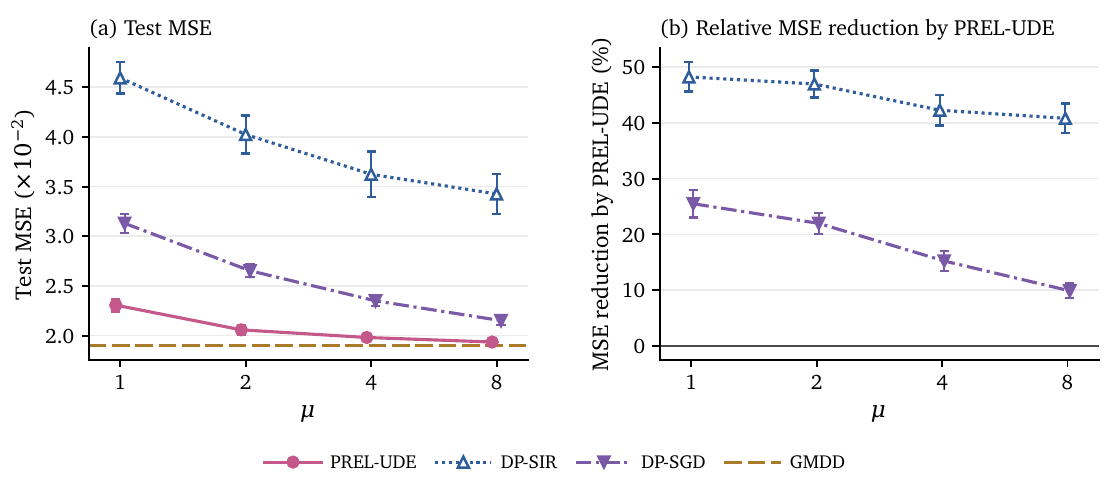}
\caption{Communities and Crime data. (a) Mean test MSE over 20 random splits, with $\pm$ one standard error; the horizontal line gives the nonprivate GMDD. (b) Relative reduction in test MSE achieved by PREL-UDE over each comparison method at the same $\mu$, mean $\pm$ one standard error over the splits.}
\label{fig:crime}
}
\end{figure}

Figure~\ref{fig:crime} shows two main findings. First, PREL-UDE gives the
most accurate private predictions at every budget. {Relative to DP-SGD and
DP-SIR, it reduces the test MSE by 10\%--28\% and 41\%--49\%, respectively.
The gain over DP-SGD is largest at the smallest budget.} Moreover, PREL-UDE at
$\mu=2$ is more accurate than every other private method at $\mu=8$. Second,
PREL-UDE performs close to the nonprivate GMDD. Its test MSE is {within 8.7\%
of that of GMDD at $\mu=2$ and within 1.5\% at $\mu=8$.}

\subsection{CIFAR-10 and STL-10 image data}
\label{subsec:real-data-cifar}

We next consider a downstream classification task with few
labeled images. A private representation is learned from the 50{,}000
CIFAR-10 training images \citep{krizhevsky2009learning}, each treated as
one protected record. It is then used to classify STL-10 images
\citep{coates2011analysis}. The two data sets share nine classes, and
STL-10 replaces frog with monkey. Among the 8000 STL-10 test images, 2400
are held out for evaluation. From the remaining images, we draw $K$
labeled images per class to train the downstream classifier and repeat
this sampling procedure 20 times.
Example images appear in
Figure~\ref{fig:stl-examples}.

\begin{figure}[!htbp]
{
\setstretch{1}
\centering
\includegraphics[width=0.88\linewidth]{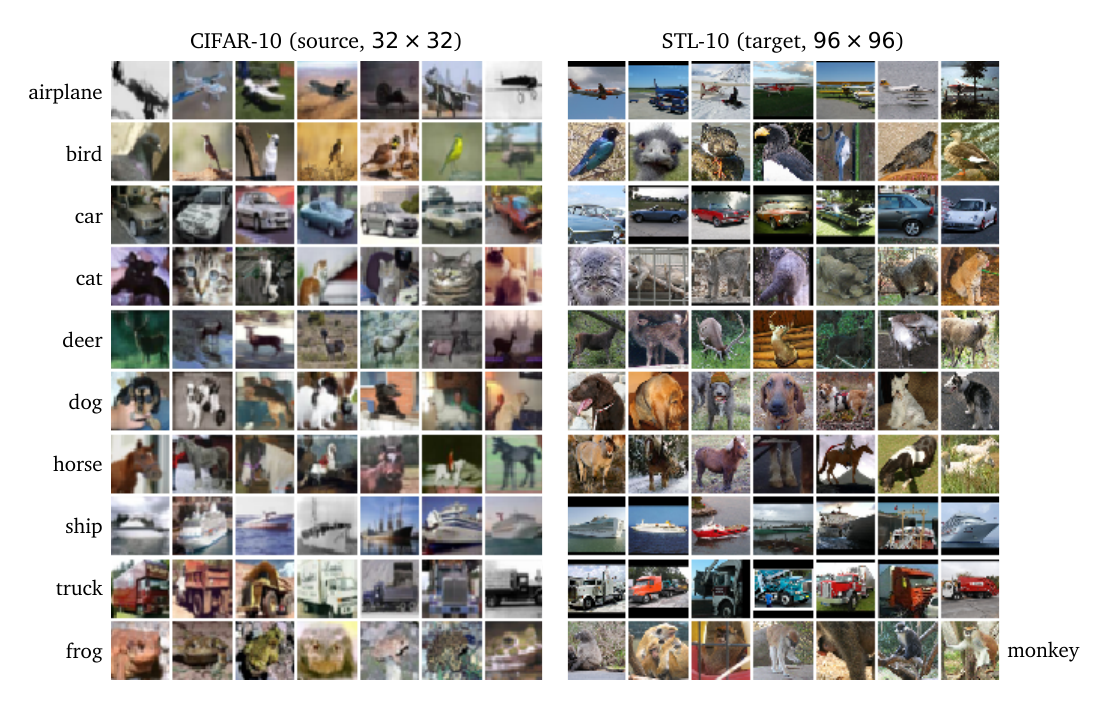}
\caption{Example images from the CIFAR-10 training set (left) and the STL-10 test set (right), seven per class. The last row shows the class that differs between the two data sets.}
\label{fig:stl-examples}
}
\end{figure}

Each image is represented by the 512 penultimate-layer features of a
ResNet-18 \citep{he2016deep} pretrained on Places365 \citep{zhou2018places}.
PREL-UDE learns a 32-dimensional representation with a
$512$--$64$--$32$--$32$ ReLU encoder and the kernel
$\kappa(y,y')=\mathbf 1\{y\neq y'\}$, which coincides with the Gaussian kernel
up to a constant factor when labels are one-hot encoded.
For DP-SGD, a ReLU encoder followed by a linear
classification layer is trained under cross-entropy loss. For each method,
we train a downstream ReLU classifier with one hidden
layer on the $K$ labeled STL-10 images per class. 
Its input combines the learned representation $\widehat R(x)$ with the 512 scaled features $x$.
Target-MLP uses $x$ only and thus does not involve
the CIFAR-10 data.

\begin{figure}[!htbp]
{
\setstretch{1}
\centering
\includegraphics[width=\linewidth]{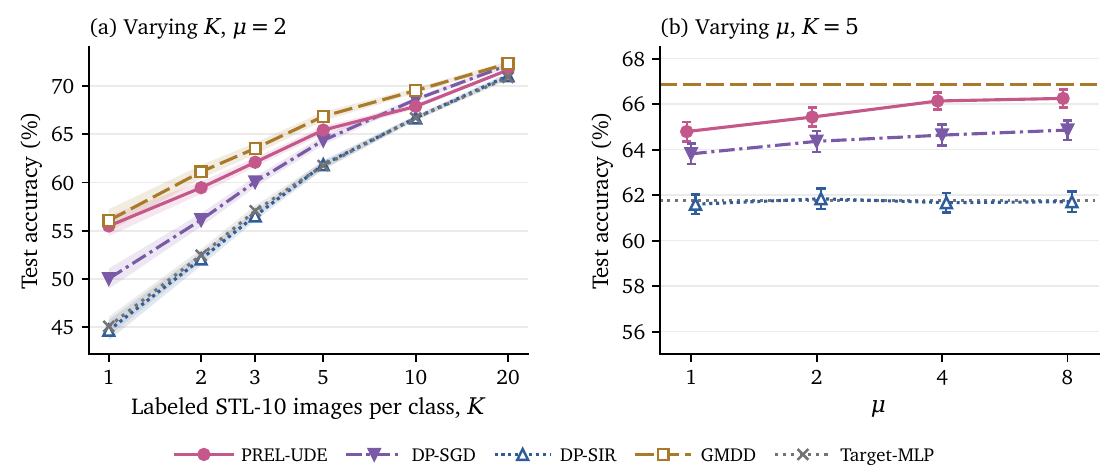}
\caption{Classification of STL-10 images with representations learned from CIFAR-10. Test accuracy (a) with $K$ labeled STL-10 images per class at $\mu=2$, with $\pm$ one standard error bands over 20 draws of the labeled images, and (b) across privacy budgets at $K=5$, with $\pm$ one standard error bars. Horizontal lines in (b) give the nonprivate GMDD and Target-MLP.}
\label{fig:cifar-transfer}
}
\end{figure}

Figure~\ref{fig:cifar-transfer} shows two main findings. First,
the advantage of PREL-UDE is largest when labeled images are scarce. 
Recall that $K$ is the public sample size used in training the classification head.
At $K=1$, its accuracy is 55.5\%, compared with
50.0\% for DP-SGD, 44.7\% for DP-SIR, and 45.1\% for Target-MLP. At
$K=5$, it has the highest accuracy among the private methods at every
budget. Second, PREL-UDE performs close to the nonprivate GMDD. At
$\mu=2$, its accuracy is within 1.7 percentage points of that of GMDD for
every $K$. At $K=5$, the gap narrows from 2.1 percentage points at $\mu=1$
to 0.6 percentage points at $\mu=8$.

}

\section{Discussion}
\label{sec:discussion}

In this paper, we propose PREL-UDE for learning deep
sufficient representations from protected data. Double clipping controls record
influence in U-statistic queries, and noisy momentum releases provide a
finite-step, record-level $\mu$-GDP guarantee for the training trajectory.
The released representation can be reused with independent data without
additional privacy loss for the training records. Our PAC-Bayesian
analysis yields an excess risk bound whose complexity term depends on the
momentum trajectory and injected noise. Under the stated conditions, this
bound gives the H\"older nonparametric rate up to logarithmic factors.
Simulations and two real data analyses demonstrate the method's
finite-sample performance in prediction and downstream tasks with limited
labeled data.

Our primary focus is on efficient training of large-scale neural networks under rigorous differential privacy guarantees. This setting differs substantially from conventional statistical models with relatively few parameters. For large-scale deep  networks, the noise required to privatize parameter updates can be substantial and may severely hinder optimization. 
We therefore introduce double clipping and noisy momentum releases to control record influence while better preserving useful gradient information during training. 

More broadly, developing better privacy training strategies for large-scale, complex neural networks remains an important direction for future research.
Furthermore, this paper assumes that all protected records are held by a single data
holder. In many applications, the records are distributed across sites
that cannot share raw data. Extending PREL-UDE to this setting is
challenging because the fourth-order U-statistic involves tuples whose
records may lie at different sites. %

\bibliography{ref}

\end{document}